\documentclass{article} 
\usepackage{iclr2027_conference,times}

\usepackage{amsmath,amsfonts,bm}

\def\eqref#1{equation~\ref{#1}}

\def\1{\bm{1}}

\DeclareMathAlphabet{\mathsfit}{\encodingdefault}{\sfdefault}{m}{sl}
\SetMathAlphabet{\mathsfit}{bold}{\encodingdefault}{\sfdefault}{bx}{n}

\usepackage{hyperref}
\usepackage{url}
\usepackage{booktabs}
\usepackage{multirow}
\usepackage{pifont} 
\usepackage{wrapfig}
\usepackage{graphicx} 

\title{Sound Follows Contact: Streaming Audio-Visual Generation with Contact-Aware State Grounding}

\author{
Zhenghao Zhang\textsuperscript{\rm 1}\thanks{
These authors contributed equally.},
Litao Li\textsuperscript{\rm 1}\footnotemark[1],
Tianyi Zeng\textsuperscript{\rm 1}\footnotemark[1],
Junchao Liao\textsuperscript{\rm 1},
Zhichao Wei\textsuperscript{\rm 1},
Ziying Zhang\textsuperscript{\rm 1},\\
\bf Wenwen Qiang\textsuperscript{\rm 2},
Siyu Zhu\textsuperscript{\rm 3},
Long Qin\textsuperscript{\rm 1}\\
{\small
\textsuperscript{\rm 1}Alibaba Cloud Computing \quad
\textsuperscript{\rm 2}Institute of Software Chinese Academy of Sciences \quad
\textsuperscript{\rm 3}Fudan University}\\
\texttt{zhangzhenghao.zzh@alibaba-inc.com}
}

\iclrfinalcopy 
\begin{document}

\maketitle

\begin{figure}[th!]
    \centering
    \includegraphics[width=1\linewidth]{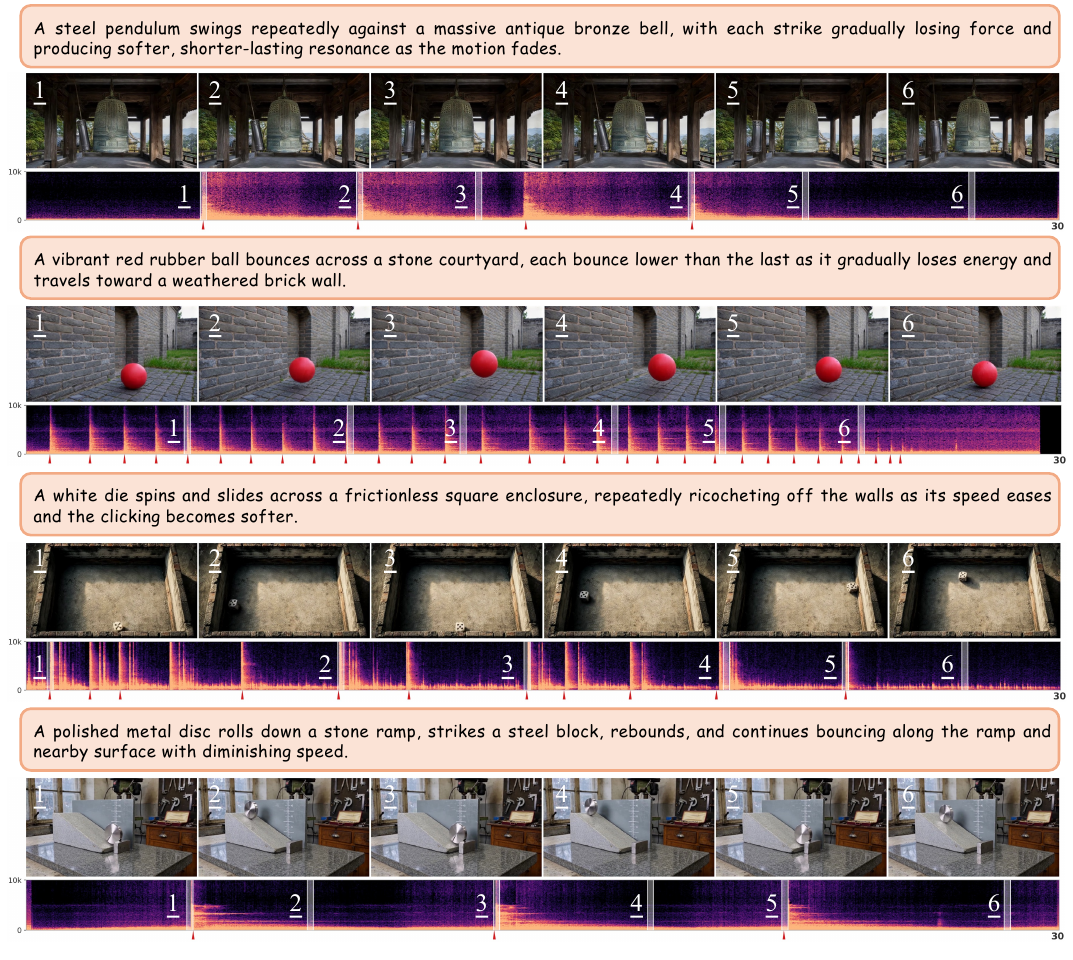}
    \caption{\textbf{Long-horizon 30\,s streaming generations from Tora-live.} 
Rows show canonical contact scenarios: impact, bounce, swing, and rolling. Each row includes sampled frames and the full-length spectrogram. Generated audio stays silent during free flight, fires synchronously at visible contacts, and ceases once the object comes to rest. Red triangles mark contacts scheduled by state rollout. See the supplementary video for full rollouts.}
\label{fig:teaser}
\end{figure}

\begin{abstract}
Streaming audio-visual generation requires sound events to align with their corresponding visual causes. In rigid-body scenes, sound timing is strictly governed by physical contact, making it highly sensitive to subtle motion errors. Under autoregressive chunk-wise rollout, these errors accumulate across transitions and manifest as delayed, missing, or spurious audio events. We formalize this failure mode as contact-phase drift, which compounds over long horizons where contact timing degrades substantially faster than perceptual quality. To address this challenge, we present \textbf{Tora-live}, a state-grounded framework for streaming audio-visual generation in contact-dominated rigid-body scenes. Tora-live augments a few-step chunk-causal generator with a compact contact-aware hybrid state that combines dominant-object kinematics with explicit contact-phase variables. This state is maintained online through lightweight state propagation, contact-phase construction, and closed-loop correction from generated video, conditioning both modalities simultaneously through current-state modulation and short-term state-history attention. We further introduce a contact-focused rollout optimization objective that encourages generated audio onsets to align with scheduled contacts while suppressing missed and spurious responses. To evaluate this setting, we build ContactBench, a benchmark for contact-dominated audio-visual generation with contact-centric alignment metrics. Experiments show that Tora-live improves contact timing, audio-visual alignment, and long-horizon robustness over strong streaming baselines while maintaining competitive perceptual quality, with gains that increase consistently with rollout length.
\end{abstract}

\section{Introduction}

Recent progress in joint audio-visual generation~\citep{deepmind2025veo3, openai2025sora2, low2025ovi, minimax2026h3, hacohen2026ltx2efficientjointaudiovisual} has enabled high-quality video synthesis with synchronized sound. However, streaming settings remain challenging~\citep{su2026omniforcingunleashingrealtimejoint, huang2026self, zhu2026causal}, where audio and video must be generated autoregressively over long horizons. In this regime, self-conditioned rollout errors accumulate across chunk transitions, progressively degrading motion consistency and cross-modal alignment.

This challenge becomes particularly acute in contact-dominated rigid-body scenes~\citep{zhang2026physrvg, chen2025physgen3d}, where salient sound events are governed by discrete contacts such as impacts, rebounds, and sliding~\citep{liao2026tora3}. For example, a falling ball should remain silent before impact, while a rolling object emits frictional sound only under sustained contact. Consequently, even subtle motion deviations can shift the underlying contact schedule, manifesting as delayed, missing, or spurious audio events during autoregressive rollout. We formalize this failure mode as contact-phase drift.

Existing streaming methods mainly improve stability through causal distillation~\citep{yin2025slow, li2026hallo}, sliding-window attention~\citep{huang2026self, su2026omniforcingunleashingrealtimejoint}, or compressed cross-modal memory~\citep{ding2026ripplerealtimestreamingaudiovideo}. While these mechanisms preserve local continuity and coarse synchronization, they do not explicitly model the contact phase that determines sound timing in rigid-body scenes. Consequently, generated videos often appear visually plausible while contact timing gradually drifts. Our experiments show that contact timing degrades substantially faster than visual perceptual quality as rollout length increases.

To address this problem, we introduce \textbf{Tora-live}, a state-grounded framework for audio-visual generation in streaming rigid-body scenes. Instead of relying on heavy physical simulation~\citep{chen2025physgen3d, liu2026realwonder}, Tora-live maintains a compact contact-aware hybrid state for the dominant motion-bearing object, anchoring contact timing during streaming generation. Specifically, this state combines short-horizon kinematics with contact-phase variables. During rollout, it is propagated within each chunk by a lightweight dynamics prior, updated through contact-phase construction, corrected from generated video in a closed loop, and injected into the audio-visual backbone through current-state modulation and short-term state-history attention.

Beyond state grounding, we optimize the model via a contact-focused rollout objective that rewards generated audio onsets aligned with scheduled contacts while penalizing missed or spurious responses. To evaluate this setting, we establish ContactBench, a dedicated benchmark comprising 240 long-horizon real-world clips across six rigid-motion regimes: impact, bounce, contact transition, swing, rolling, and scraping. Each sample is comprehensively annotated with verified state trajectories and reference contact timestamps, supported by contact-centric temporal alignment metrics.  Extensive experiments show that Tora-live improves contact timing, audio-visual alignment, and long-horizon robustness across diverse rigid-body scenarios while maintaining competitive perceptual quality, with gains scaling consistently with rollout length.

Our contributions are summarized as follows:
\begin{itemize}
\item We identify contact-phase drift as a key failure mode in streaming rigid-body audio-visual generation and show that contact timing deteriorates faster than perceptual quality under long-horizon autoregressive rollout.
\item We propose Tora-live, a state-grounded streaming framework that maintains and injects a compact contact-aware hybrid state to stabilize contact-timed audio-visual generation. Figure~\ref{fig:teaser} shows representative 30-second generations, where contact-triggered sound events remain aligned with visible impacts, bounce, and rolling transitions over long horizons.
\item We introduce a contact-focused rollout optimization objective that improves alignment between scheduled contact events and generated audio onsets under autoregressive streaming.
\item We establish ContactBench, a benchmark comprising 240 long-horizon real-world clips across six contact regimes, equipped with verified annotations and contact-centric metrics to rigorously assess streaming audio-visual synchronization.
\end{itemize}

\section{Related Work}

\paragraph{Streaming audio-visual generation.}
Recent joint audio-visual generators, including JavisDiT~\citep{liu2025javisdit}, Ovi~\citep{low2025ovi}, LTX-2~\citep{hacohen2026ltx2efficientjointaudiovisual}, and MOVA~\citep{openmossteam2026movascalablesynchronizedvideoaudio}, achieve strong perceptual quality but operate in an offline manner. Several streaming approaches extend causal distillation~\citep{yin2025slow}, self-forcing~\citep{huang2026self}, and recurrent memory~\citep{cui2025selfforcingminutescalehighqualityvideo} to dual-stream generation~\citep{su2026omniforcingunleashingrealtimejoint, li2026hallo, ding2026ripplerealtimestreamingaudiovideo}. These methods improve streaming stability by maintaining history context and cross-modal attention, but they do not explicitly model the contact phase that governs sound timing.

\paragraph{Structured and physics-aware generation.}
Another line of work guides video synthesis with structural conditions or explicit dynamics. In audio-visual generation, AVControl~\citep{benyosef2026avcontrolefficientframeworktraining}, MMControl~\citep{li2026mmcontrolunifiedmultimodalcontrol}, MAVIN~\citep{liu2026mavinmultishotaudiovisualgeneration}, and Tora3~\citep{liao2026tora3} introduce external guidance such as bounding boxes, depth maps, or motion trajectories. In visual generation, methods such as PhysGen3D~\citep{chen2025physgen3d}, NewtonGen~\citep{yuan2025newtongen}, and RealWonder~\citep{liu2026realwonder} incorporate physics engines or numerical differential equation solvers to enforce dynamic plausibility. In offline video-to-audio synthesis, PAVAS \citep{hyun2026pavas} estimates object-level mass and metric velocity via 3D reconstruction to modulate impact acoustics from existing videos, while FlatSounds \citep{li2026benchmarking} benchmarks physical and temporal responses on pre-recorded clips. However, these simulation and offline estimation pipelines rely on heavy numerical integration, multi-stage particle mechanics, or full-video 3D reconstruction, which introduce substantial latency and do not address cross-chunk drift when video and audio are generated jointly.
Our setting instead requires a lightweight, contact-aware state representation that is inexpensive to propagate online and directly anchors sound emission timing.

\begin{figure}[th!]
    \centering
    \includegraphics[width=1\linewidth]{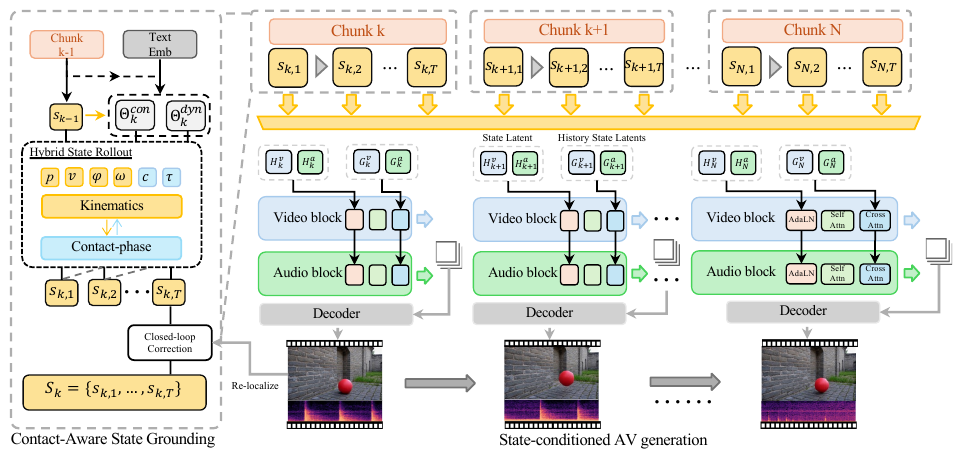}
    \caption{\textbf{Overview of Tora-live.}
A compact contact-aware state is maintained online as a contact-timing anchor throughout streaming inference. Within each chunk, the state is rolled out under a lightweight dynamics prior together with contact-phase construction, then corrected from generated video before being passed to the next chunk. The aligned current state and short-term state history are used to condition both video and audio generation across chunk transitions.}
    \label{fig:overview}
\end{figure}

\section{Method}
\label{sec:method}

\subsection{Overview}
\label{sec:overview}

Tora-live builds on LTX-2.3~\citep{hacohen2026ltx2efficientjointaudiovisual}, which we distill into a four-step chunk-causal generator following~\citep{su2026omniforcingunleashingrealtimejoint}, denoted as LTX-2.3$^\dagger$. Generation proceeds in synchronized chunks: at chunk $k$, the model predicts video and audio latents $(V_k, A_k)$ conditioned on previously generated chunks $\{(V_j, A_j)\}_{j<k}$. The central idea is to augment chunk-causal generation with a compact contact-aware hybrid state for the dominant motion-bearing object, instead of introducing full physical simulation into the streaming loop.

The framework consists of three parts: contact-aware state grounding, state-conditioned audio-visual generation, and contact-focused rollout optimization. Figure~\ref{fig:overview} summarizes the online inference pipeline: Tora-live maintains a compact contact-aware state throughout streaming inference and uses it to condition both modalities across chunk transitions. We further optimize the generator with a contact-focused rollout objective to improve realized contact timing under self-conditioned streaming.

\subsection{Contact-Aware State Grounding}
\label{sec:state}

For chunk $k$, Tora-live maintains a state sequence
\begin{equation}
S_k=\{s_{k,1},\ldots,s_{k,T}\}, \qquad
s_{k,t}=[p_{k,t}, v_{k,t}, \phi_{k,t}, \omega_{k,t}, c_{k,t}, \tau_{k,t}] \in \mathbb{R}^{10},
\label{eq:state}
\end{equation}
where $p_{k,t}$ and $v_{k,t}$ denote position and translational velocity, $\phi_{k,t}$ and $\omega_{k,t}$ denote the in-plane principal orientation of the dominant motion-bearing object and its angular rate, and $(c_{k,t},\tau_{k,t})$ encode contact phase through a backward-looking contact field and a forward time-to-contact.  The state is maintained at frame rate, while only a small set of chunk-level parameters is predicted once per chunk:
\begin{equation}
\Theta_k^{\mathrm{dyn}}=(a_k,\lambda_k,\mu_k,\lambda^\omega_k), \qquad
\Theta_k^{\mathrm{con}}=(n_k,\rho_k,e_k),
\label{eq:param}
\end{equation}
where $\Theta_k^{\mathrm{dyn}}$ controls short-horizon state evolution and $\Theta_k^{\mathrm{con}}$ defines a chunk-local contact proxy~\citep{chen2025physgen3d, liu2026realwonder}. Here $a_k$ is a chunk-level driving term, $\lambda_k$ and $\lambda_k^\omega$ are translational and angular damping coefficients, and $\mu_k$ controls local reversion toward the chunk-initial state. The contact parameters $(n_k,\rho_k)$ specify the support proxy, while $e_k$ controls the restitution strength at scheduled contact.

\paragraph{Hybrid state rollout.}
Given the corrected state at the end of chunk $k-1$ and the predicted parameters $(\Theta_k^{\mathrm{dyn}}, \Theta_k^{\mathrm{con}})$, we roll out the state sequence of chunk $k$ frame by frame. We first propagate the kinematic channels with a lightweight second-order dynamics prior~\citep{rao1995mechanical}:
\begin{equation}
\dot p = v,\qquad
\dot\phi=\omega,\qquad
\dot v = a_k-\lambda_k v-\mu_k\,(p-p_{k,0}),\qquad
\dot\omega=-\mu_k\,(\phi-\phi_{k,0})-\lambda^{\omega}_k\omega.
\label{eq:kine}
\end{equation}

We then construct the contact phase from the propagated state. At each frame, we evaluate a signed clearance between the propagated body position and the support proxy. A sign change in this clearance between consecutive frames indicates a scheduled contact event. Based on the resulting event sequence, each frame is assigned a forward event clock $\tau_{k,t}$ that measures the time to the nearest scheduled contact ahead.

At the same time, we infer a frame-wise contact regime
$r_{k,t}\in\{\textsc{free},\textsc{sustain},\textsc{rest}\}$
from the current clearance together with the normal and tangential components of the velocity. This regime determines whether the object is freely moving, in sustained contact, or at rest near contact. The backward contact field $c_{k,t}$ is then constructed from the most recent scheduled contact together with the current regime, so that $\tau_{k,t}$ provides anticipatory timing and $c_{k,t}$ captures residual or ongoing contact effects.

Finally, when a scheduled contact is reached with an approaching normal velocity, we apply a contact-aware velocity update controlled by the restitution parameter $e_k$. As the normal approach speed decreases, the effective update strength is reduced, allowing repeated impacts to transition smoothly into sustained contact or rest. 

Contact-phase construction is interleaved with frame-wise kinematic rollout, so the inferred contact regime can directly affect subsequent motion within the same chunk.

\paragraph{Closed-loop correction.}
After chunk $k$ is generated, we decode its last frames, re-localize the dominant motion-bearing object, and extract an observed state $s_{k,T}^{\mathrm{obs}}$ from the generated video. We then fuse its kinematic channels with those of the rolled-out state:
\begin{equation}
\bar{s}_{k,T}
=
(1-\lambda_{\mathrm{corr}})\, s_{k,T}
+
\lambda_{\mathrm{corr}}\, s_{k,T}^{\mathrm{obs}},
\label{eq:corr}
\end{equation}
where the fusion is applied only to the kinematic channels and $\lambda_{\mathrm{corr}}\in[0,1]$ controls the correction strength. This update re-anchors the state to realized visual evidence while preserving temporal continuity across chunks.

After correction, the contact-phase channels are rebuilt from the corrected kinematics. The corrected state at the end of chunk $k$ initializes chunk $k+1$, closing the streaming state loop.

\subsection{State-Conditioned Audio-Visual Generation}
\label{sec:inject}

Tora-live conditions both modalities on the contact-aware state. The current state sequence is aligned to the video and audio timelines separately and injected through two complementary mechanisms.

First, the current state modulates the latent features through modality-specific adaptive normalization:
\begin{equation}
(\gamma_m,\beta_m)=\Gamma_m(H_k^m),\qquad
\hat X_k^m=\gamma_m\odot\mathrm{Norm}(X_k^m)+\beta_m,
\label{eq:modulation}
\end{equation}
where $m\in\{v,a\}$, $X_k^m$ denotes the latent features of the current chunk, and $H_k^m$ denotes the aligned current state for modality $m$.

Second, the current chunk attends to the corrected states of the most recent $L$ chunks:
\begin{equation}
\tilde X_k^m=\mathrm{Attn}(\hat X_k^m,G_k^m),
\label{eq:history_attn}
\end{equation}
where $G_k^m$ denotes the aligned short-term state history for modality $m$. Current-state modulation provides chunk-local conditioning on the predicted contact phase, while state-history attention preserves recent motion and contact continuity across chunk transitions.

\subsection{Contact-Focused Rollout Optimization}
\label{sec:train}

The state grounding module is first initialized on simulated rigid-body rollouts and then jointly trained with the audio-visual generator under the chunk-causal streaming protocol. Here we focus on the rollout-level objective that directly improves realized contact timing under self-conditioned streaming generation.

\begin{wrapfigure}{r}{0.5\textwidth}
    \centering
    \includegraphics[width=\linewidth]{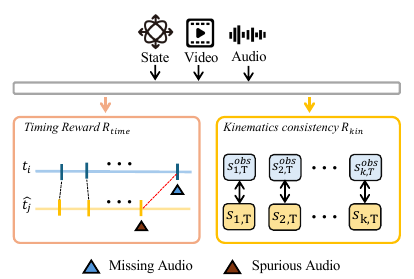}
    \caption{\textbf{Overview of contact-focused rollout optimization~(CFRO).}}
    \label{fig:cfro}
\end{wrapfigure}

Figure~\ref{fig:cfro} illustrates contact-focused rollout optimization. Let $\{t_i\}_{i=1}^{N_s}$ denote the scheduled contacts produced by the frozen state rollout and $\{\hat t_j\}_{j=1}^{N_o}$ the detected audio onsets in the generated output. After one-to-one matching within a tolerance window~\citep{dixon1980detection}, we define the contact-focused timing reward
\begin{equation}
R_{\mathrm{time}} =
\frac{1}{N_s}\sum_{(i,j)\in P}
\exp\Big(-\frac{|t_i - \hat{t}_j|}{\sigma_0}\Big)
- \eta\Big(\frac{n_{\mathrm{miss}}}{N_s} + \frac{n_{\mathrm{extra}}}{N_o}\Big),
\end{equation}
where $n_{\mathrm{miss}} = N_s - |P|$ and $n_{\mathrm{extra}} = N_o - |P|$ count missed and spurious onsets.

To preserve consistency between sound timing and the motion that should cause it, we add a rollout-level kinematic consistency term
\begin{equation}
R_{\mathrm{kin}}=-\frac{1}{K}\sum_k\left\lVert s_{k,T}^{\mathrm{obs}}-s_{k,T}\right\rVert_2^2,
\label{eq:rmot}
\end{equation}
where the norm is evaluated on the kinematic channels only. The total reward is
\begin{equation}
R = R_{\mathrm{time}} + \alpha_{\mathrm{kin}} R_{\mathrm{kin}}.
\label{eq:rtotal}
\end{equation}
We optimize this objective with FlowGRPO~\citep{liu2026flow}, where the frozen state grounding module provides the rollout-level contact schedule during self-conditioned training.

\section{Experiment}

\subsection{Experimental Setup}

\textbf{Training data.}
We train Tora-live on a rigid-motion audio-visual ‌dataset collected from
VGGSound~\citep{chen2020vggsoundlargescaleaudiovisualdataset},
ACAV-100M~\citep{lee2021acav100mautomaticcurationlargescale}, and
OpenVid1M~\citep{nan2025openvid1mlargescalehighqualitydataset}.
After filtering for rigid or object-centric motion, the ‌dataset contains about $1.4$M clips.
We additionally use $60$K clean rigid-body videos rendered with Genesis~\citep{Genesis} for simulation-based state initialization.

\textbf{Implementation Details.}
Each synchronized 1\,s chunk contains 3 video latent frames and 25 audio latent frames. We use a state history of $L=2$ chunks. The chunk-level parameter predictor is a lightweight two-layer transformer encoder. It takes the previous chunk's clean video latent and state sequence, the object mask from closed-loop correction, and the prompt embedding. Each input is tokenized separately and projected to width $512$. We initialize the dominant object's position and orientation from its first-frame SAM3 mask~\citep{carion2026sam3segmentconcepts}. Qwen3.5-Omni~\citep{qwenteam2026qwen35omnitechnicalreport} predicts a prior for the initial translational and angular velocities from the first frame and prompt. For contact-focused rollout optimization, we use $\sigma_0=0.08$\,s, $\eta=0.3$, and $\alpha_{\mathrm{kin}}=0.2$ by default. For LTX-2.3$^\dagger$, we first regress the causal student onto $3$K ODE trajectories sampled from LTX-2.3, then distill it against the teacher with a distribution-matching objective. For CFRO, we draw $16$ rollouts per prompt with the same first frame, normalize advantages within each prompt group, and train for $300$ steps.

\textbf{Benchmarks.}
Our main evaluation is conducted on ContactBench, a benchmark of 240 clips covering six rigid-motion regimes. The clips are curated from OpenVid1M, Pexels and self-recorded videos, retaining continuous single-shot scenes with a single dominant moving rigid body and identifiable contact transients while excluding interfering speech or music. 

\textbf{Metrics.}
We evaluate perceptual quality with Temporal Consistency (TC)~\citep{zheng2025vbench20advancingvideogeneration}, Fr\'echet Video Distance (FVD)~\citep{unterthiner2019fvd}, and Fr\'echet Audio Distance (FAD)~\citep{kilgour2018fr}. For audio-visual alignment, we report FGAS~\citep{liao2026tora3}, defined as the cosine similarity between video frames and synchronized audio features in the latent space of CAV-MAE Sync~\citep{araujo2025cav}, together with three contact-centric metrics: Contact Timing Error (CTE), Missed Contact Rate (MCR), and Spurious Onset Rate (SOR). Runtime is measured on a single H100 GPU at $480$P.

We first detect visual contact candidates and audio onset candidates from the generated sample, then query Qwen3.5-Omni~\citep{qwenteam2026qwen35omnitechnicalreport} to verify whether each candidate corresponds to a visible contact event or a salient audio onset. Nearby duplicates within 60\,ms are merged.

Let the visible contacts be
$\{t_i^{\mathrm{vis}}\}_{i=1}^{N_c}$ and the detected audio onsets be
$\{\hat t_j\}_{j=1}^{N_o}$.
We assign onsets to visible contacts by the one-to-one matching
\begin{equation}
H = \arg\min_{P\in\mathcal{M}} \sum_{(i,j)\in P}\big|t^{\mathrm{vis}}_i - \hat t_j\big|, \qquad N_{\mathrm{hit}} = |H|,
\label{eq:matching}
\end{equation}
where $\mathcal{M}$ is the set of maximal one-to-one matchings whose pairs satisfy $\left|t_i^{\mathrm{vis}}-\hat t_j\right|\le \Delta_{\mathrm{hit}}=0.2$\,s~\citep{dixon1980detection}. We solve Eq.~\ref{eq:matching} with the Hungarian algorithm after masking out cost entries above $\Delta_{\mathrm{hit}}$.

The three contact-centric metrics are
\begin{equation}
\mathrm{CTE} = \frac{1}{N_{\mathrm{hit}}}\sum_{(i,j)\in H}\big|t^{\mathrm{vis}}_i - \hat t_j\big|, \qquad
\mathrm{MCR} = 1 - \frac{N_{\mathrm{hit}}}{N_c}, \qquad
\mathrm{SOR} = 1 - \frac{N_{\mathrm{hit}}}{N_o}.
\label{eq:metrics}
\end{equation}
We compute each contact-centric metric per clip and then average.
If no contact event is present in the reference video within the evaluation window and $N_{\mathrm{c}}= N_{\mathrm{o}}=0$, we set $\mathrm{CTE}=0$ and $\mathrm{MCR}=\mathrm{SOR}=0$.
If $N_c = 0$ but $N_o > 0$, every onset is spurious and we set $\mathrm{SOR}=1$, excluding CTE and MCR from the average.
If $N_o = 0$ but $N_c > 0$, we set $\mathrm{MCR}=1$ and $\mathrm{CTE}=0.2$\,s, excluding SOR.
Otherwise, if both sets are non-empty and no hit survives, we set $\mathrm{CTE}=0.2$\,s and $\mathrm{MCR}=\mathrm{SOR}=1$.

\subsection{Main Results}

\begin{table}[!ht]
\caption{\textbf{Comparison on ContactBench at $5$\,s.} LTX-2.3$^{\dagger}$ denotes our streaming adaptation of LTX-2.3, trained on the same data and optimization settings as Tora-live, but without the proposed state grounding or CFRO. We use MMAudio-Large~\citep{cheng2025mmaudio} for dubbing. Best and second best per column are \textbf{bold} and \underline{underlined}.}
\centering\small\setlength{\tabcolsep}{4pt}
\begin{tabular}{lcccccccc}
\toprule
& \multicolumn{4}{c}{AV alignment} & \multicolumn{3}{c}{Perceptual quality} & Cost \\
\cmidrule(lr){2-5}\cmidrule(lr){6-8}\cmidrule(lr){9-9}
Method & CTE$\downarrow$ & MCR$\downarrow$ & SOR$\downarrow$ & FGAS$\uparrow$
       & TC$\uparrow$ & FVD$\downarrow$ & FAD$\downarrow$ & Runtime$\downarrow$ \\
\midrule
\multicolumn{9}{l}{\textit{Offline joint audio-visual models}}\\
Ovi & 0.144 & 0.406 & 0.334 & 0.185 & 0.798 & 301.7 & 2.52 & 134\,s  \\
MOVA & 0.117 & 0.295 & 0.257 & 0.214 & 0.826 & 258.3 & 2.15 & 837\,s  \\
LTX-2.3 & 0.108 & 0.269 & 0.254 & 0.211 &  \underline{0.852} & \textbf{218.8} & 1.94 & 90\,s  \\
\midrule
\multicolumn{9}{l}{\textit{Cascaded video to audio}}\\
LTX-2.3$^{\dagger}$ + MMAudio  & \underline{0.088} & \underline{0.224} & 0.200 & 0.212
                    & 0.836 & 234.2 & 2.24 & 10.2\,s  \\

RealWonder + MMAudio & 0.091 & 0.229 & 0.206 & 0.210 & 0.812 & 276.4 & 2.31 & 28.4 s \\

\midrule
\multicolumn{9}{l}{\textit{Streaming models}}\\
OmniForcing
  & 0.158 & 0.418 & 0.428 & 0.179 & 0.782 & 328.6 & 2.92 & \textbf{6.8\,s}  \\
LTX-2.3$^{\dagger}$  & 0.093 & 0.232 & \underline{0.189} & \underline{0.216}
                    & 0.836 & 234.2 & \underline{1.83} & \underline{7.4\,s}  \\
\textbf{Tora-live}           & \textbf{0.072} & \textbf{0.182} & \textbf{0.158} &  \textbf{0.243} & \textbf{0.861} 
                    & \underline{221.5} & \textbf{1.71} & 8.0\,s  \\
\bottomrule
\end{tabular}
\label{tab:main}
\end{table}

Table~\ref{tab:main} shows that Tora-live improves contact-sensitive audio-visual alignment while preserving competitive perceptual quality. Compared with the streaming baseline LTX-2.3$^{\dagger}$, it consistently improves all contact-centric metrics, reducing CTE from $0.093$ to $0.072$, MCR from $0.232$ to $0.182$, and SOR from $0.189$ to $0.158$, while also improving FGAS from $0.216$ to $0.243$. In terms of generation quality and efficiency, Tora-live achieves the best TC and FAD, maintains competitive FVD, and incurs only a minimal latency overhead of $0.6$\,s over LTX-2.3$^{\dagger}$. Specifically, this additional cost over a 5 s rollout consists of 0.36 s for segmentation, 0.04 s for state extraction, 0.02 s for closed-loop correction, and 0.18 s for state injection. 

The cascaded V2A baselines illustrate that local timing correction and explicit visual physics simulation alone are insufficient. Because MMAudio conditions on each decoded video chunk before synthesizing sound, LTX-2.3$^\dagger$ + MMAudio performs relatively well on local contact timing. However, independently synthesized audio chunks introduce splice artifacts and timbre drift, resulting in worse FAD and lower FGAS than both Tora-live and LTX-2.3$^\dagger$. Similarly, pairing the physics-engine-driven streaming video generator RealWonder \citep{liu2026realwonder} with chunk-wise MMAudio lacks joint audio-visual contact conditioning and still suffers from cross-chunk audio drift, while requiring 28.4 s per 5 s clip due to its 14.3 s upfront 3D scene reconstruction.

\begin{table}[!t]
\caption{\textbf{Long-horizon behavior on ContactBench.} LTX-2.3 supports at most $20$\,s per
generation.}
\centering\footnotesize
\setlength{\tabcolsep}{4pt}
\begin{tabular}{@{}l*{12}{c}@{}}
\toprule
& \multicolumn{4}{c}{LTX-2.3 (offline)} & \multicolumn{4}{c}{LTX-2.3$^\dagger$} & \multicolumn{4}{c}{\textbf{Tora-live}} \\
\cmidrule(lr){2-5}\cmidrule(lr){6-9}\cmidrule(lr){10-13}
\textbf{Metric} & \textbf{5\,s} & \textbf{10\,s} & \textbf{20\,s} & \textbf{30\,s}
& \textbf{5\,s} & \textbf{10\,s} & \textbf{20\,s} & \textbf{30\,s}
& \textbf{5\,s} & \textbf{10\,s} & \textbf{20\,s} & \textbf{30\,s} \\
\midrule
CTE$\downarrow$ & 0.108 & 0.114 & 0.127 & -- & 0.093 & 0.106 & 0.132 & 0.160 & \textbf{0.072} & \textbf{0.081} & \textbf{0.099} & \textbf{0.121} \\
MCR$\downarrow$ & 0.269 & 0.285 & 0.312 & -- & 0.232 & 0.271 & 0.338 & 0.392 & \textbf{0.182} & \textbf{0.197} & \textbf{0.231} & \textbf{0.276} \\
SOR$\downarrow$ & 0.254 & 0.267 & 0.291 & -- & 0.189 & 0.219 & 0.272 & 0.316 & \textbf{0.158} & \textbf{0.167} & \textbf{0.198} & \textbf{0.234} \\
FGAS$\uparrow$ & 0.211 & 0.207 & 0.201 & -- & 0.216 & 0.205 & 0.185 & 0.171 & \textbf{0.243} & \textbf{0.235} & \textbf{0.222} & \textbf{0.212} \\
TC$\uparrow$ & 0.852 & 0.847 & 0.832 & -- & 0.836 & 0.826 & 0.807 & 0.774 & \textbf{0.861} & \textbf{0.853} & \textbf{0.836} & \textbf{0.816} \\
\bottomrule
\end{tabular}
\label{tab:longhorizon}
\end{table}

Table~\ref{tab:longhorizon} shows that the advantage of Tora-live becomes larger as rollout length increases. From $5$\,s to $30$\,s, the contact-centric metrics of Tora-live deteriorate substantially more slowly than those of LTX-2.3$^{\dagger}$, and FGAS also decreases more gradually. The same trend appears when comparing with the offline teacher: although LTX-2.3$^{\dagger}$ initially benefits from adaptation to rigid-motion data, this advantage is gradually eroded as rollout errors accumulate, and by $20$\,s the offline model overtakes it on both CTE and MCR.

More importantly, contact-centric metrics deteriorate faster than perceptual quality in both streaming systems, showing that contact timing is the more fragile failure mode under long-horizon rollout. For LTX-2.3$^{\dagger}$, CTE, MCR, and SOR increase by $72\%$, $69\%$, and $67\%$, whereas temporal inconsistency $1-\mathrm{TC}$ increases by only $38\%$. For Tora-live, the corresponding increases are reduced to $68\%$, $52\%$, and $48\%$, versus $32\%$ for $1-\mathrm{TC}$. This shows that Tora-live improves not only short-horizon alignment, but also the long-horizon stability of contact timing.

\begin{figure}[th!]
    \centering
    \includegraphics[width=1.0\linewidth]{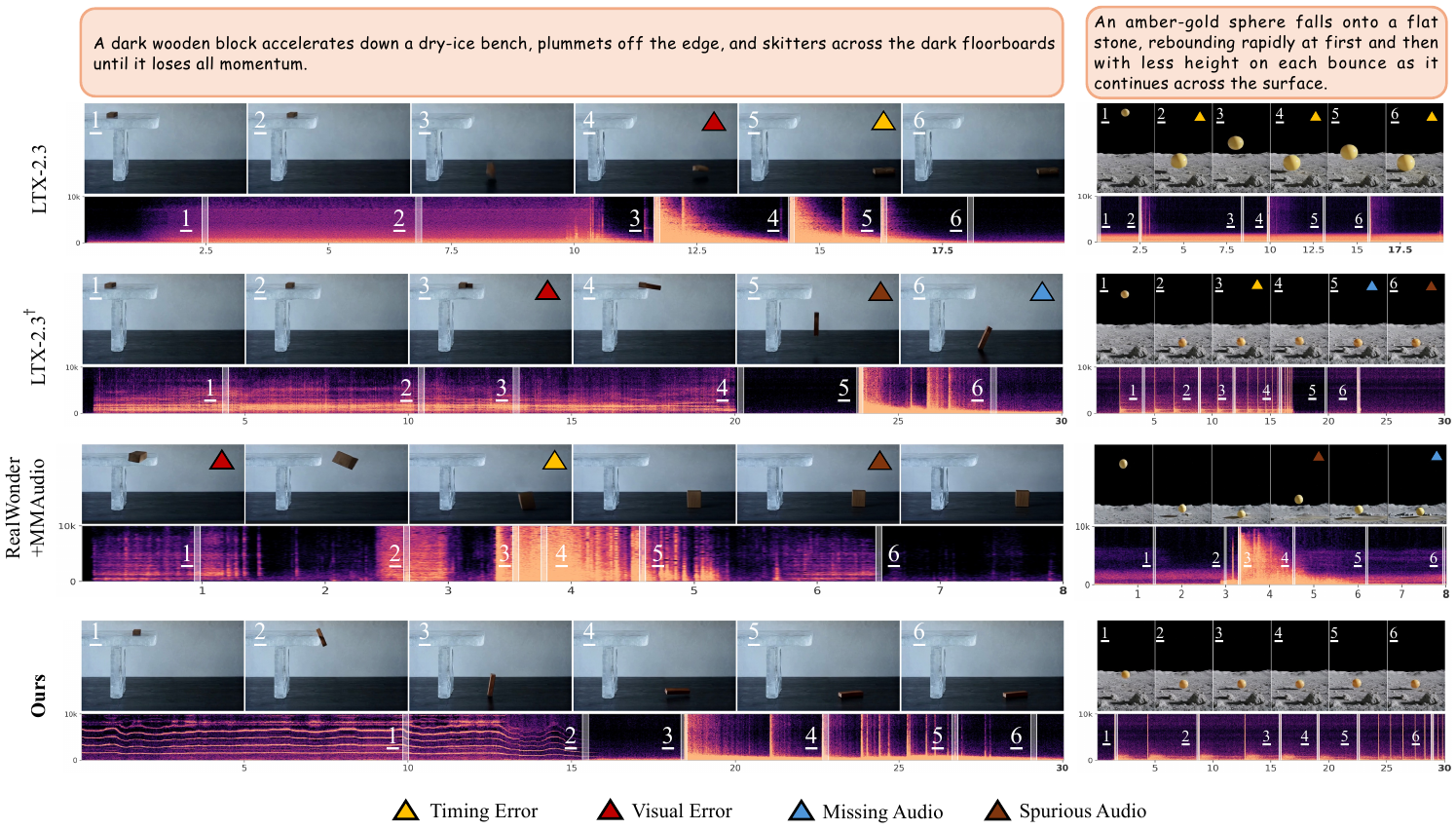}
\caption{\textbf{Qualitative comparison on long-range contact-dominated scenes.}
Examples show falling-sliding and bouncing dynamics with repeated contacts.
Yellow, red, blue, and orange markers denote timing error, visual error, missing audio, and spurious audio, respectively.}
    \label{fig:qual_compare}
\end{figure}

Figure~\ref{fig:qual_compare} shows two representative 30-second comparisons. Even the offline teacher LTX-2.3 exhibits occasional long-range visual or timing errors, while the streaming baseline LTX-2.3$^\dagger$ shows additional rollout-related failures such as premature or missing audio around visible contact.  While RealWonder + MMAudio generates plausible physics-guided trajectories, its decoupled chunk-wise audio synthesis still leads to missing, spurious, or mistimed contact sounds. In contrast, Tora-live preserves more stable motion and more accurate contact-timed sound generation over long horizons.

\textbf{Human validation.}
We compare Tora-live against LTX-2.3 and LTX-2.3$^{\dagger}$ on paired 20\,s generations, using the same first frame and prompt within each pair. Excluding pairs whose majority contact timing alignment (CTA) judgment is a tie, CTE, MCR, and SOR agree with human CTA preference on 87.2\%, 83.6\%, and 81.2\% of pairs, respectively, compared with 70.4\% for FGAS.

\subsection{Ablation Studies}

\begingroup
\setlength{\intextsep}{7pt plus 1pt minus 1pt}

\begin{table}[!ht]
\setlength{\abovecaptionskip}{4pt}
\setlength{\belowcaptionskip}{3pt}
\caption{\textbf{Ablations on ContactBench at 20\,s.} Row $\star$ is the reference configuration
(full hybrid state, both injection mechanisms, $\lambda_{\mathrm{corr}}\! = \!0.3$, no CFRO); each row in
(a)--(d) changes one component of this reference.}
\centering\small\setlength{\tabcolsep}{3.5pt}
\begin{tabular}{@{}llccccccc@{}}
\toprule
& & \multicolumn{4}{c}{AV alignment} & \multicolumn{3}{c}{Perceptual quality} \\
\cmidrule(lr){3-6}\cmidrule(lr){7-9}
Component & Configuration & CTE$\downarrow$ & MCR$\downarrow$ & SOR$\downarrow$ & FGAS$\uparrow$ & TC$\uparrow$ & FVD$\downarrow$ & FAD$\downarrow$ \\
\midrule
& LTX-2.3$^{\dagger}$(baseline) & 0.132 & 0.338 & 0.272 & 0.185 & 0.807 & 269.4 & 1.95 \\
& $\star$Reference: state grounding only & 0.112 & 0.286 & 0.214 & 0.211 & 0.826 & 254.7 & 1.85 \\
\midrule
\multirow{3}{*}{\shortstack[l]{\textit{(a) State}\\\textit{content}}}
& kinematic only $(p,v,\phi,\omega)$ & 0.129 & 0.324 & 0.268 & 0.189 & 0.810 & 265.5 & 1.93 \\
& kinematic + $c$ & 0.119 & 0.292 & 0.230 & 0.205 & 0.814 & 261.2 & 1.87 \\
& kinematic + $\tau$ & 0.115 & 0.288 & 0.242 & 0.206 & 0.820 & 257.6 & 1.88 \\
\midrule
\multirow{2}{*}{\shortstack[l]{\textit{(b) State}\\\textit{injection}}}
& modulation only & 0.114 & 0.284 & 0.278 & 0.195 & 0.798 & 273.9 & 1.96 \\
& history attention only & 0.124 & 0.302 & 0.226 & 0.203 & 0.822 & 256.3 & 1.86 \\
\midrule
\multirow{2}{*}{\shortstack[l]{\textit{(c) Closed-loop}\\\textit{correction}}}
& open loop, $\lambda_{\mathrm{corr}}\!=\!0$ & 0.130 & 0.306 & 0.260 & 0.203 & 0.813 & 263.6 & 1.90 \\
& hard replacement, $\lambda_{\mathrm{corr}}\!=\!1$ & 0.124 & 0.290 & 0.234 & 0.197 & 0.805 & 271.4 & 1.93 \\
\midrule
\multirow{2}{*}{\shortstack[l]{\textit{(d) Training}\\\textit{strategy}}}
& w/o simulation initialization & 0.117 & 0.296 & 0.222 & 0.208 & 0.822 & 256.9 & 1.86 \\
& + CFRO, i.e. \textbf{Tora-live} & \textbf{0.099} & \textbf{0.231} & \textbf{0.198} & \textbf{0.222} & \textbf{0.836} & \textbf{245.8} & \textbf{1.79} \\
\bottomrule
\end{tabular}
\label{tab:ablation}
\end{table}

\begin{figure}[!ht]
    \centering
    \setlength{\abovecaptionskip}{5pt}
    \includegraphics[width=1.0\linewidth]{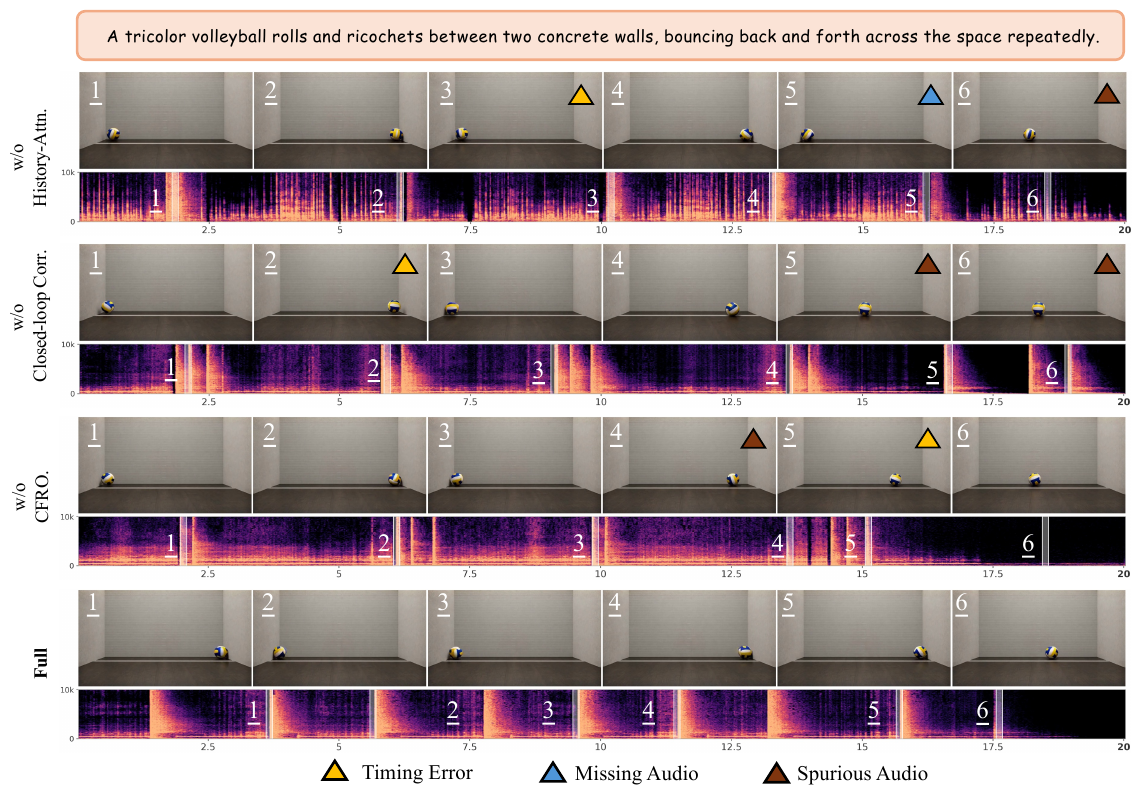}
    \caption{\textbf{Qualitative ablation on a long-range impact-and-rolling scene.}
Removing history attention, closed-loop correction, or CFRO leads to distinct contact-timing failures.
The full model preserves tighter alignment and cleaner decay to silence.}
    \label{fig:ablation_qual}
\end{figure}

All ablations are evaluated at $20$\,s. Row $\star$ in Table~\ref{tab:ablation} is the reference configuration with the full contact-aware hybrid state, both injection mechanisms, and $\lambda_{\mathrm{corr}}=0.3$, before contact-focused rollout optimization (CFRO). Relative to the baseline LTX-2.3$^{\dagger}$, state grounding alone already yields substantial gains in AV alignment while also improving TC, FVD, and FAD. This confirms that explicit contact-aware state grounding is the main source of improvement over the streaming baseline.

\begin{samepage}
The kinematic-only variant remains close to the baseline, but adding either $c$ or $\tau$ recovers much of the improvement. The full hybrid state performs best overall, indicating that recent-contact memory and future contact timing are complementary. Modulation mainly preserves chunk-local timing, while history attention better supports cross-chunk continuity; together they best balance contact timing and perceptual quality. Open-loop propagation outperforms hard replacement on FGAS and perceptual quality but performs worse on all three contact-centric metrics; the fusion rule in Eq.~\ref{eq:corr} gives the best overall balance. Removing simulation-based initialization degrades all metrics, while CFRO further improves contact-centric alignment, with the largest gain on MCR, indicating improved recovery of weak or missing contact-triggered responses.
\par\end{samepage}

Figure~\ref{fig:ablation_qual} visualizes the corresponding failure modes. The absence of history attention breaks cross-chunk continuity, producing delayed or spurious sound events. Without closed-loop correction, the predicted physical state drifts from realized motion to misalign impacts. Finally, removing CFRO leaves the generator vulnerable to premature or false collisions. The full model eliminates all three failure types, sustaining robust contact-timed synchronization through to rest.


\textbf{Multi-object limitations.} Tora-live uses the dominant motion-bearing object as a temporal anchor for streaming generation. In Figure~\ref{fig:multi_object}, motion and sound remain well synchronized in the co-motion example and at the first-hop collision in the billiards scene. By contrast, later impacts in the Newton's cradle example depend on momentum transfer across a chain of interacting objects. The dominant-object state does not model sequential force transmission across untracked bodies, and contact timing drifts at these later impacts.

\begin{figure}[!ht]
    \centering
    \setlength{\abovecaptionskip}{5pt}
    \includegraphics[width=\linewidth]{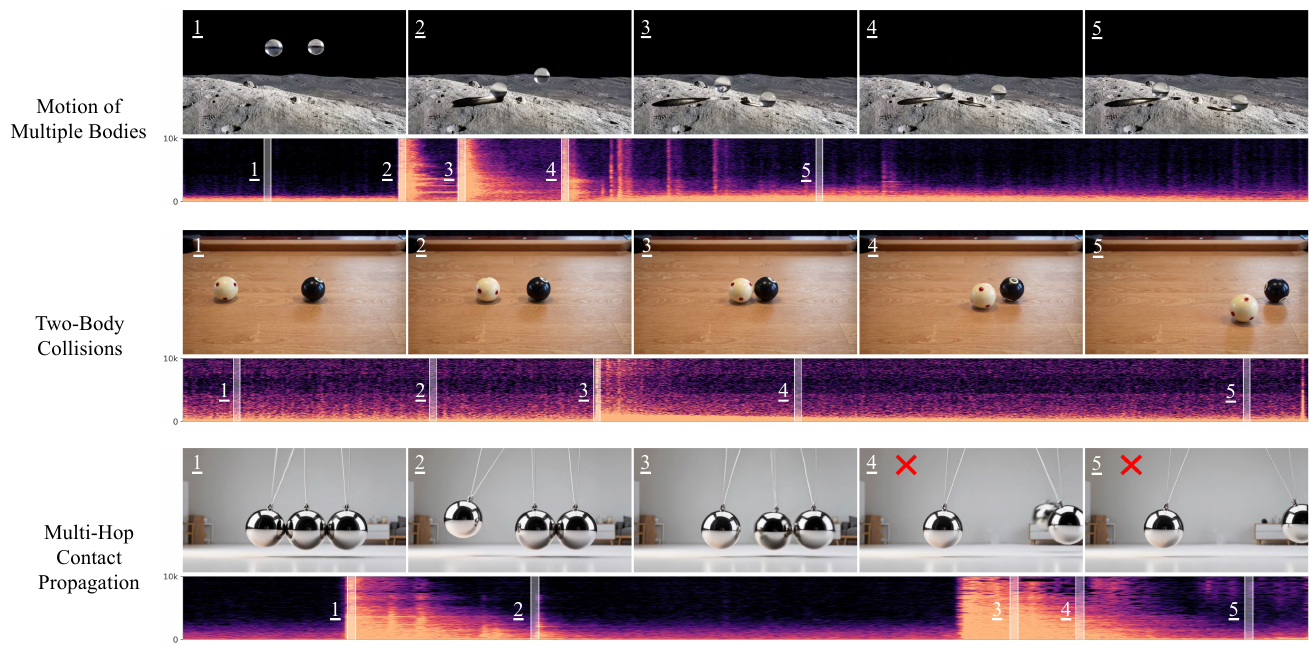}
    \caption{Qualitative results on multi-object interaction scenes. Co-motion and first-hop collisions involving the tracked primary object remain well synchronized, whereas untracked multi-hop transfers exhibit drift.}
    \label{fig:multi_object}
\end{figure}
\endgroup

\section{Conclusion}

We presented Tora-live, a state-grounded framework for streaming audio-visual generation in contact-dominated rigid-body scenes. Our central finding is that long-horizon streaming failure is often driven by contact-phase drift, where self-conditioned rollout errors accumulate into delayed, missing, or spurious sound events around visible contacts. By maintaining a compact contact-aware hybrid state throughout streaming inference and optimizing the generator with contact-focused rollout supervision, Tora-live improves contact-centric audio-visual alignment and long-horizon robustness while preserving competitive perceptual quality. We also introduced ContactBench, a benchmark for contact-dominated streaming audio-visual generation with contact-centric alignment metrics. The current dominant-object state does not model multi-hop contact propagation or enforce strict physical consistency. Extending this formulation to multi-object relational states is a direction for future work.





\bibliography{iclr2027_conference}
\bibliographystyle{iclr2027_conference}
\end{document}